# An Exact Positivstellensatz Certificate, Equality Characterization, and Lean 4 Formal Proof of a Cyclic Inequality: A Case Study of Capability-Driven Upgrades to the DMVK Verification Kernel

**Yue Zhang**

Nanjing Qimeng Xinghui Technology Co., Ltd.
Email: zy457689023@outlook.com
https://www.modelscope.cn/studios/xuanxixue/mse-q2524918-verify

**Abstract.** We present a rigorous proof of a cyclic inequality on Math Stack Exchange (problem Q2524918) that had received no formal answer since its posting in November 2017: for nonnegative reals $x, y, z$ with $x^2 + y^2 + z^2 = 12$, we prove $\sum_{\text{cyc}} (x + y)/(4 + yz) \geq 3/2$. The proof is carried by a constrained Positivstellensatz certificate. After normalizing to the first octant of the sphere $u^2 + v^2 + w^2 = 3$, $u, v, w \geq 0$, we encode the complementary-slackness condition at the equality point $(1, 1, 1)$ through a difference-basis quadratic parameterization. Using an Adam eigenvalue-penalty search on an exact integer nullspace basis followed by LLL lattice reduction and rational reconstruction with a common terminating-decimal denominator, we obtain exact rational Gram matrices and multiplier polynomials whose denominators all divide $20000$; moreover, the reduced quadratic form of the free SOS block admits an exact $LDL^{\mathsf{T}}$ factorization with all pivots positive, which proves equality if and only if $x = y = z = 2$. Alongside the mathematical proof, we upgrade our verification kernel DMVK with a multi-block Positivstellensatz exact rational verifier and Lean source exporter, and fix a silent fallback to core Lean tactics caused by failed full Mathlib .olean mapping on Windows. The same certificate is then cross-checked along three complementary verification paths that use different exact checking implementations: exact rational Schur-complement verification by DMVK (CERTIFIED), Lean 4.37.1 kernel compilation of both the cleared-denominator polynomial form and the original fractional statement (relying only on propext, Classical.choice, Quot.sound, with no sorryAx), and a script using only the Python standard library fractions.Fraction. The certificate, sources, supplementary bundle, and pinned links are provided with the paper, and we explicitly discuss limitations and provenance boundaries.

---

## 1. Introduction and Source Verification

For cyclic rational inequalities under compact constraints (such as a fixed sphere or simplex), local minima, boundary minima, and saddle-type stationary points coexist, so classical substitution and mean-value arguments often fail to close. Interactive theorem provers (Lean, Isabelle, Coq) guarantee logical soundness, but general-purpose tactics (e.g., nlinarith) rarely discover higher-degree sum-of-squares certificates unaided. Conversely, floating-point semidefinite programming (SDP) solutions are numerical approximations and cannot by themselves constitute rigorous proofs. Constrained Positivstellensatz certificates bridge this gap: numerical optimization only searches, while exact rational arithmetic and proof-assistant kernels decide.

The problem studied here is MSE question Q2524918 on Math Stack Exchange (MSE). Its exact text and status were verified on December 25, 2026 through the official Stack Exchange API v2.3 (endpoints /questions/2524918 and /questions/2524918/answers); the raw JSON responses are archived with the supplementary material (Appendix B and the snapshots/ directory), and summarized in Table 1. We note that pages carrying the same problem also appear on OLM and Hoc24 with the same page date, 2017-11-17; we therefore refer to it only as "the MSE problem studied here" and make no claim about a unique first posting venue. The candidate was initially screened from the public dataset InequalityBench-Unified (entry INEQ-007746, field truth_status marked as open, licensed under CC-BY-NC-4.0), and we cross-checked the original post via the official API.

**Table 1. Original MSE problem metadata and public status (source: official Stack Exchange API v2.3)**

| Field | Value | Note |
| --- | --- | --- |
| Question ID | 2524918 | https://math.stackexchange.com/q/2524918 |
| Title | Prove this inequality $\sum_{cyc} \frac{x+y}{4+yz} \geq \frac{3}{2}$ | Original English title |
| creation_date | 1510936245 | November 17, 2017 (UTC) |
| answer_count | 0 | answers endpoint returned [] |
| is_answered | false | Boolean flag false |
| tags | inequality | Inequality tag |

Original statement: Let $x, y, z$ be nonnegative real numbers with $x^2 + y^2 + z^2 = 12$. Prove that $\dfrac{x+y}{4+yz} + \dfrac{y+z}{4+xz} + \dfrac{x+z}{4+xy} \geq \dfrac{3}{2}$.

Two provenance boundaries must be stated honestly. First, an answer count of zero on MSE only implies that no formal answer exists under that public post as of verification; it cannot rule out unpublished proofs, proofs in unindexed forums, or private communications. We claim a publicly inspectable machine proof, and discuss publication etiquette in Section 7. Second, the original problem only asks for a proof of the inequality and notes that equality is attained at $(2, 2, 2)$ (each of the three summands equals $(2+2)/(4+4) = 1/2$, summing to $3/2$). We go further and prove from the exact positive definiteness of the reduced quadratic form of the free block that equality holds if and only if $x = y = z = 2$ (Theorem 6.1).

Our second contribution stems from an engineering principle: when an auxiliary verification tool cannot handle the target task, upgrade the tool rather than lowering mathematical standards to fit it. DMVK (Deterministic Mathematical Verification Kernel) previously supported only single-Gram sum-of-squares certificate verification for unconstrained ordinary polynomials (sos-check). It could neither verify multi-multiplier Positivstellensatz certificates with sphere-equality and orthant-nonnegativity constraints, nor translate externally computed multi-block Gram certificates into Lean kernel-checkable proofs. We therefore upgraded DMVK specifically (adding a roughly 750-line psatz.rs module, CLI commands psatz-check and psatz-lean, and upgraded Lean/Mathlib bindings), and used the upgraded tool to complete the verification loop of this problem.

## 2. Mathematical Reduction and Local Geometry

**Proposition 2.1 (Equivalence to the Sphere Normalization)**

With $u = x/2$, $v = y/2$, $w = z/2$, the original statement is equivalent to: for all reals $u, v, w$ satisfying $u^2 + v^2 + w^2 = 3$ and $u, v, w \geq 0$, we have $g(u, v, w) \geq 3$, where

$$g(u, v, w) = \frac{u+v}{1+vw} + \frac{v+w}{1+wu} + \frac{w+u}{1+uv}.$$

Proof: Substituting $x = 2u$, etc., gives $x^2 + y^2 + z^2 = 4(u^2 + v^2 + w^2) = 12$, i.e., $u^2 + v^2 + w^2 = 3$, and nonnegativity transfers equivalently. Moreover,

$$\frac{x+y}{4+yz} = \frac{2u+2v}{4+4vw} = \frac{1}{2} \cdot \frac{u+v}{1+vw},$$

so summing the three analogous terms gives $\text{LHS} = \frac{1}{2}g(u,v,w)$, hence $\text{LHS} \geq \frac{3}{2}$ is equivalent to $g \geq 3$. The third summand in the original post is written $(x+z)/(4+xy)$, which coincides with the cyclic term by commutativity of addition. □

Let $D = (1+vw)(1+wu)(1+uv)$. On the constraint set $u, v, w \geq 0$, we always have $D \geq 1 > 0$, so $g(u,v,w) = N/D$ where $N$ is the common numerator. Thus $g \geq 3$ is equivalent to $P(u,v,w) = N - 3D \geq 0$, a degree-6 polynomial with integer coefficients and 24 nonzero terms. Its exact expansion is (also checked term by term in the Lean kernel):

$$\begin{aligned} P(u,v,w) = {} & -3u^2v^2w^2 + u^3vw + u^2v^2w + u^2vw^2 + uv^3w + uv^2w^2 + uvw^3 \\ & -3u^2vw - 3uv^2w - 3uvw^2 + u^2v + 2u^2w + 2uv^2 + 3uvw + uw^2 \\ & + v^2w + 2vw^2 - 3uv - 3uw - 3vw + 2u + 2v + 2w - 3 \end{aligned} \tag{2.1}$$

Direct substitution of $(u,v,w) = (1,1,1)$ gives $P(1,1,1) = 0$ exactly (the monomials cancel, and the difference-basis construction also forces every nonnegative summand to vanish there). Crucially, $P$ is not a globally nonnegative polynomial.

**Proposition 2.2 (Failure of Global Nonnegativity and Saddle Geometry)**

(i) $P$ changes sign on $\mathbb{R}^3$ and is therefore not a sum-of-squares (SOS) polynomial. (ii) The point $(1,1,1)$ is a nondegenerate saddle point of $g$ on $\mathbb{R}^3$: its gradient vanishes and the eigenvalues of its Hessian are $-1$ (multiplicity 1) and $5/4$ (multiplicity 2). (iii) Under the sphere constraint $u^2 + v^2 + w^2 = 3$, the point $(1,1,1)$ is a strict local minimum, with tangent Hessian $\frac{5}{4}I_2$.

The exact arguments are as follows: (i) At the off-sphere point $(u,v,w) = (1/10,0,0)$, we have $g(1/10,0,0) = 1/5$ and $D = 1$, so substituting into (2.1) yields the exact rational value $P(1/10,0,0) = N - 3D = 1/5 - 3 = -14/5 < 0$. Any sum of squared real polynomials is everywhere nonnegative on $\mathbb{R}^3$, so $P$ cannot be an unconstrained SOS. This explains why bare-SOS templates (adding only a constant $\lambda$ and a sphere constraint) failed at the outset.

(ii) Exact symbolic differentiation of $g$ in SymPy gives $\nabla g(1,1,1) = (0,0,0)$ and full-space Hessian

$$\nabla^2 g(1,1,1) = \begin{pmatrix} 1/2 & -3/4 & -3/4 \\ -3/4 & 1/2 & -3/4 \\ -3/4 & -3/4 & 1/2 \end{pmatrix},$$

whose eigenvectors are the radial direction $(1,1,1)$ (eigenvalue $-1$) and two orthogonal tangential directions (eigenvalue $5/4$ with multiplicity 2). Along the diagonal, $g(t,t,t) = 6t/(1+t^2)$ has derivative $6(1-t^2)/(1+t^2)^2$, vanishing at $t = 1$, with second derivative $g''_{tt}(1) = -3$ (unit radial curvature $-3/3 = -1$), confirming a local maximum along the radial ray.

(iii) The sphere constraint has gradient $(2,2,2)$; by symmetry $\nabla g = \lambda(2,2,2)$ gives Lagrange multiplier $\lambda = 0$. Hence the Lagrangian $\mathcal{L} = g - \lambda(u^2 + v^2 + w^2 - 3)$ has the same Hessian as $\nabla^2 g(1,1,1)$. Using the orthonormal tangent basis $e_1 = (1, -1, 0)/\sqrt{2}$ and $e_2 = (1, 1, -2)/\sqrt{6}$, direct matrix computation gives the exact tangent Hessian

$$H_{\text{tan}} = \begin{pmatrix} e_1^\top \nabla^2 g\, e_1 & e_1^\top \nabla^2 g\, e_2 \\ e_2^\top \nabla^2 g\, e_1 & e_2^\top \nabla^2 g\, e_2 \end{pmatrix} = \begin{pmatrix} 5/4 & 0 \\ 0 & 5/4 \end{pmatrix} = \frac{5}{4} I_2,$$

which is strictly positive definite, confirming a strict local minimum on the sphere. This mixed curvature (unconstrained saddle, constrained minimum) means any relaxation ignoring the equality constraint must also absorb negative radial curvature.

## 3. Positivstellensatz Template with Multipliers Vanishing at Equality

For the compact semialgebraic set $K = \{(u, v, w) \in \mathbb{R}^3 : u^2 + v^2 + w^2 = 3,\ u, v, w \geq 0\}$, Schmüdgen- and Putinar-type Positivstellensatze guarantee representations in terms of sum-of-squares and equality multipliers under positivity conditions on $K$. Here the objective vanishes at $(1, 1, 1)$ (non-strict inequality), so arbitrary SOS multipliers often yield only approximate feasibility. The key to exact tightness is encoding the complementary-slackness condition directly into the template basis.

**Definition 3.1 (Difference-Basis Quadratic Parameterization)**

Let the ordinary monomial basis be $\mathcal{M} = \{m_0, m_1, \ldots, m_{n-1}\}$ with constant $m_0 = 1$, and define the difference basis $\tilde{m}_i = m_i - m_0$ for $i = 1, \ldots, n-1$. Parameterize the sum of squares by a reduced symmetric matrix $Q \in \mathbb{R}^{(n-1)\times(n-1)}$ as

$$S(u, v, w) = \sum_{i,j=1}^{n-1} Q_{ij}\, \tilde{m}_i \tilde{m}_j.$$

The difference basis offers two decisive advantages. First, every difference monomial $\tilde{m}_i$ evaluates to $1 - 1 = 0$ at $(1, 1, 1)$; consequently, whenever $Q$ is positive semidefinite, $S(1, 1, 1) = 0$ holds identically for any choice of $Q$. The nonlinear vanishing condition of complementary slackness is thereby converted into a linear basis change that consumes no nonlinear constraint budget. Second, it parameterizes polynomials flat at the equality point as an ordinary linear subspace, keeping the subsequent linear system integer-valued.

When exporting to an external verifier, the difference basis is absorbed into an ordinary Gram matrix via congruence. Let the basis-change matrix $T$ $(n \times (n-1))$ have column $c$ given by $T_{0,c} = -1$, $T_{c+1,c} = 1$, and zeros elsewhere. The ordinary-basis Gram matrix is

$$G = TQT^\top, \qquad S(u, v, w) = \mathbf{v}_{\mathcal{M}}(u, v, w)^\top G\, \mathbf{v}_{\mathcal{M}}(u, v, w),$$

where $\mathbf{v}_{\mathcal{M}}$ is the column vector of ordinary monomials. The exported JSON certificate stores $G$ (ordinary basis, ordinary symmetric matrix), so a verifier need not know about difference bases and only performs standard $v^\top G v$ expansion and PSD tests.

During offline numerical search over reduced parameters (the upper-triangular entries of $Q$), each off-diagonal parameter $Q_{ij}$ $(i < j)$ maps to basis polynomial $2\, \tilde{m}_i \tilde{m}_j \cdot (\text{multiplier})$ and each diagonal $Q_{ii}$ to $\tilde{m}_i^2 \cdot (\text{multiplier})$, matching exact polynomial dictionary multiplication. The full template used in this work is given in Table 2.

**Table 2. Block structure of the Positivstellensatz template (parameter dimension 378)**

| Block | Multiplier | Ordinary basis (count) | Reduced dim. | Reduced / exported size |
| --- | --- | --- | --- | --- |
| $S_0$ (pure SOS) | $1$ | $\mathcal{M}_{\leq 3}$ (20) | 19 | $19 \times 19$ / $20 \times 20$ |
| $uS_u$ | $u$ (constr. 1) | $\mathcal{M}_{\leq 2}$ (10) | 9 | $9 \times 9$ / $10 \times 10$ |
| $vS_v$ | $v$ (constr. 2) | $\mathcal{M}_{\leq 2}$ (10) | 9 | $9 \times 9$ / $10 \times 10$ |
| $wS_w$ | $w$ (constr. 3) | $\mathcal{M}_{\leq 2}$ (10) | 9 | $9 \times 9$ / $10 \times 10$ |
| $uvS_{uv}$ | $uv$ (constr. 1·2) | $\mathcal{M}_{\leq 1}$ (4) | 3 | $3 \times 3$ / $4 \times 4$ |
| $vwS_{vw}$ | $vw$ (constr. 2·3) | $\mathcal{M}_{\leq 1}$ (4) | 3 | $3 \times 3$ / $4 \times 4$ |
| $wuS_{wu}$ | $wu$ (constr. 3·1) | $\mathcal{M}_{\leq 1}$ (4) | 3 | $3 \times 3$ / $4 \times 4$ |
| $H \cdot g_0$ (equality) | $u^2 + v^2 + w^2 - 3$ | $\mathcal{M}_{\leq 4}$ (35) | — | 35 free coeffs |

Here $\mathcal{M}_{\leq d} = \{u^i v^j w^k :\ i, j, k \in \mathbb{Z}_{\geq 0},\ i + j + k \leq d\}$ ordered lexicographically by $(i + j + k, i, j, k)$ with constant $m_0 = 1$ first. The number of reduced upper-triangular parameters of the seven SOS blocks is $\binom{20}{2} + 3\binom{10}{2} + 3\binom{4}{2} = 190 + 135 + 18 = 343$; together with the 35 free coefficients of $H$, the parameter vector has dimension $343 + 35 = 378$. Equating coefficients of all 84 distinct monomials occurring in the identity yields an integer linear system

$$Ay = b, \qquad A \in \mathbb{Z}^{84 \times 378}, \quad b \in \mathbb{Z}^{84}.$$

Floating-point SVD confirms that $A$ has rank 81 and nullity 378-81=297; the 84-81=3 redundant equations are strictly consistent with the right-hand side (initial least-squares residual $2.96 \times 10^{-14}$). Thus the template is consistent at the purely linear-algebraic level, and the entire difficulty lies in the positive-semidefinite cone constraints.

Two kinds of Gram matrices must be distinguished. The reduced matrices $Q_b$ used in the numerical search live on the $(n_b - 1)$-dimensional difference basis and may be strictly positive definite; the exported ordinary-basis matrices $G_b = TQ_bT^{\mathsf{T}}$ are necessarily singular because $T$ is $n_b \times (n_b - 1)$ of full column rank (rank at most $n_b - 1$). Hence PSD verification must allow zero pivots, and the 'minimum eigenvalue' column in Table 3 is only a floating-point margin indicator for the reduced matrices $Q_b$, not for the exported $G_b$.

# 4. Numerical Search and Exact Rational Reconstruction

## 4.1 Comparison of Numerical Search Strategies

We report the behavior of three numerical approaches transparently, so that an incidental success is not mistaken for a universally reliable algorithm:

(1) Alternating projections between the affine subspace $\{y : Ay = b\}$ and the Cartesian product of PSD cones. Coupled with a large 297-dimensional nullspace and singular Gram kernels induced by the collapsing difference basis at $(1, 1, 1)$, iterates drift inside the nullspace and diverge, with minimum eigenvalues dropping to as low as $-265$.

(2) Fixed-step ADMM: using a fixed penalty $\rho$ in the presence of a large unconstrained nullspace caused primal residuals to grow geometrically by a factor of about $1.071$, characteristic of numerical infeasibility/stagnation between convex sets. We also note that projecting onto $\ker A$ requires the nullspace basis $N \in \mathbb{R}^{378 \times 297}$ of the parameter space rather than the left singular vectors $U$ (which span column space).

(3) Nullspace parameterization + Adam eigenvalue penalty (adopted): writing $y = y_{\text{part}} + Nz$ with $z \in \mathbb{R}^{297}$, $Ay = b$ holds for every $z$, reducing constrained search to unconstrained nonsmooth optimization. We minimize the squared hinge penalty of eigenvalues below a target margin $\mu$:

$$L(z) = \sum_{b=1}^{7} \sum_{\lambda_j(G_b)<\mu} \left(\lambda_j(G_b) - \mu\right)^2,$$

computing the gradient analytically via symmetric eigendecomposition backpropagation and multiplying by $N^\top$ (off-diagonal entries scaled by 2 to account for symmetric sharing). Using Adam with margin annealing of $\mu$ and learning-rate warmup, we obtained a strictly interior point for all seven blocks (minimum eigenvalue approximately $5.0075 \times 10^{-3}$).

## 4.2 LLL Integer Nullspace Basis and Uniform Terminating-Decimal Rationalization

Going from a floating-point feasible point $y_{\text{num}}$ to an exact rational certificate, a common trap is to round free variables and back-substitute through $A_{\text{piv}}^{-1}$. The inverse of the pivot submatrix $A_{\text{piv}}$ contains denominators with dozens of digits; back-substitution inflates every coefficient denominator to the scale of $10^{70}$, and expanded Gram entries acquire numerators of 151 decimal digits. In our tests, such large-denominator certificates did pass the Lean kernel twice (in about 403 s), but Lean's ring tactic forms least common multiples across thousands of rational denominators during normalization, taking over 30 minutes without finishing under heavier CPU load.

To eliminate this bottleneck entirely, we designed a small-integer parameterization (Algorithm 1):

Algorithm 1. Construction of short-decimal exact rational certificates

Input: integer matrix $A \in \mathbb{Z}^{84 \times 378}$, integer vector $b \in \mathbb{Z}^{84}$, converged floating-point interior point $y_{\text{num}}$.

Step 1 (small-integer particular solution): greedily select 81 linearly independent pivot columns and 81 independent rows; run exact rational Gauss–Jordan elimination to obtain $y_{\text{part}} = y_{\text{int}}/D_0$ ($D_0$ = least common multiple of denominators). Here $D_0 = 2$.

Step 2 (integer nullspace basis + LLL): compute the exact rational nullspace basis with SymPy nullspace(), scale each basis vector by the LCM of denominators and divide by its GCD to get primitive integer vectors, forming $B \in \mathbb{Z}^{378 \times 297}$. Apply LLL reduction to the rows of $B^\top$ to obtain $B_{\text{LLL}}$ whose entries satisfy $|B_{\text{LLL}}(i,j)| \leq 2$ and exactly $A \cdot B_{\text{LLL}} = 0$.

Step 3 (integer back-substitution over a common denominator): set $S = 10^k$ (starting at $k = 4$) and $D = D_0 \cdot S$. Fit $z_{\text{num}}$ to $y_{\text{num}} \approx y_{\text{part}} + B_{\text{LLL}} z_{\text{num}}$ by least squares, and let $m = \text{round}(S\, z_{\text{num}}) \in \mathbb{Z}^{297}$. Form the integer numerator vector

$$Y_{\text{int}} = S \cdot y_{\text{int}} + D_0 \cdot B_{\text{LLL}}\, m \;\in\; \mathbb{Z}^{378}, \qquad y_{\text{rat}} = \frac{1}{D} Y_{\text{int}}.$$

Step 4 (exact verification): verify that $A y_{\text{rat}} = b$ holds with zero rational residual and check exact rational Schur-complement PSD of every exported Gram matrix $G_b$. If any block fails PSD, increment $k$ (enlarging $S$ and $D$ to reduce rounding perturbation) and retry.

**Proposition 4.1 (Exact Linear Feasibility of the Uniform-Denominator Construction)**

The vector $y_{\text{rat}}$ produced in Step 3 of Algorithm 1 satisfies $A y_{\text{rat}} = b$ as an exact rational identity (zero residual), and every component denominator divides $D = D_0 \cdot S$.

Proof: From $A y_{\text{int}} = D_0 b$, $A B_{\text{LLL}} = 0$, and closure under integer linear combinations,

$$A Y_{\text{int}} = A(S\, y_{\text{int}}) + A(D_0 B_{\text{LLL}} m) = S D_0 b = D\, b,$$

and dividing by $D$ gives $Ay_{\mathrm{rat}} = b$. Since $Y_{\mathrm{int}}$ is integer-valued, every reduced denominator of $Y_{\mathrm{int}}/D$ divides $D$. Hence all denominators only involve prime factors 2 and 5 (for $D_0 = 2$), bounding least common multiples during Lean's ring normalization. During implementation, omitting the factor $D_0$ (which inadvertently halved the free direction $z$ and moved it out of the interior) was immediately caught by exact PSD verification and fixed—a concrete reminder that exact checking is indispensable. □

For this problem, Algorithm 1 passed all exact checks at the very first setting $k = 4$ ($S = 10^4$, $D = 20000$). In the exported ordinary-basis Gram matrices of orders $20, 10, 10, 10, 4, 4, 4$ and in $H$, the largest reduced denominator is $10000$ (all dividing $20000$), and the largest absolute numerator in every block is at most $20453$.

**Table 3. Summary of exact checks on the seven exported Gram blocks**

| Block | mult indices | Size | Max \|num.\| | Max den. | $S_b(1,1,1)$ | Min eig.* | Exact test |
|---|---|---|---|---|---|---|---|
| 0 ($S_0$) | [] | 20×20 | 17661 | 10000 | 0 | $5.0513×10^{-3}$ | PASS |
| 1 ($S_u$) | [1] | 10×10 | 8663 | 10000 | 0 | $1.1291×10^{-2}$ | PASS |
| 2 ($S_v$) | [2] | 10×10 | 6823 | 10000 | 0 | $1.1213×10^{-2}$ | PASS |
| 3 ($S_w$) | [3] | 10×10 | 20453 | 10000 | 0 | $1.1926×10^{-2}$ | PASS |
| 4 ($S_{uv}$) | [1,2] | 4×4 | 903 | 10000 | 0 | $1.9801×10^{-2}$ | PASS |
| 5 ($S_{vw}$) | [2,3] | 4×4 | 2197 | 10000 | 0 | $2.0143×10^{-2}$ | PASS |
| 6 ($S_{wu}$) | [3,1] | 4×4 | 1019 | 10000 | 0 | $2.7514×10^{-2}$ | PASS |

Note: the minimum eigenvalues are floating-point reference values of the reduced matrices $Q_{\mathrm{red}}$, reported only to illustrate strict interior margins. Formal acceptance rests exclusively on exact rational Schur-complement tests (PASS), never on floating-point eigenvalues. Values $S_b(1,1,1) = 0$ are exact rational sums.

## 5. Verification Architecture: The DMVK Exact Kernel and Lean 4 Export

### 5.1 Upgrading DMVK with a Positivstellensatz Module

Upgraded DMVK (version 0.2.0) introduces a dedicated module src/psatz.rs (about 750 lines of Rust) and two CLI commands: psatz-check (exact rational verification) and psatz-lean (export and run Lean kernel proof after exact verification passes). The kernel itself does not attempt complete automatic Positivstellensatz search (which is done by external scripts); instead it treats any external certificate as untrusted input and verifies it strictly. This follows the established trust principle of separating search from verification.

**Table 4. Schema fields and safety rules of the psatz-v1 certificate format**

| Field | Type | Semantics and enforced rules |
| --- | --- | --- |
| schema | string | Must be "psatz-v1"; others rejected |
| vars（可选但强烈建议） | string[] | Maps dimensions to internal slots by variable name |
| blocks[].mult | int[] | Nonnegative constraint indices (product if >1); equality indices forbidden |
| blocks[].basis | int[][] | Distinct monomial exponents; length 1..=64 matching number of free variables |
| blocks[].gram | string[][] | Exact rationals (int or a/b); decimal floats rejected; exact Schur PSD required |
| eq_mults[].constraint | integer | Must be the index of an equality (=) constraint |
| eq_mults[].terms | object[] | Each item has exp and coeff, forming free polynomial H |

The explicit vars field is not cosmetic; it was added after a real caught failure. DMVK's internal variable table (VarTable) assigns slots in the order variables first appear in the proposition string. Because our polynomial string was sorted by total degree and exponent, the first linear term was in $w$, making the internal slot order $[w, v, u]$ rather than $[u, v, w]$. During development, a certificate for which the Python generator claimed zero residual failed DMVK verification with 50 nonzero residual monomials. The independent verifier immediately exposed the coordinate permutation. With vars:["u","v","w"], the verifier permutes coordinates by variable name, and unit tests cover reversed, unknown, and duplicate variable names.

In psatz problem preparation, the target polynomial of $P \geq 0$ is $\mathrm{lhs} - \mathrm{rhs}$ (and $\mathrm{rhs} - \mathrm{lhs}$ for $P \leq 0$). Constraints $>=, >$ map to nonnegativity sources $g = \mathrm{lhs} - \mathrm{rhs} \geq 0$ (closed-semialgebraic semantics; $>$ is not treated as a strict-positivity certificate), $<=, <$ map to $\mathrm{rhs} - \mathrm{lhs}$, and $=$ maps to $E = \mathrm{lhs} - \mathrm{rhs}$. Open-set constraints $\neq$ are rejected. The exact identity checked is

$$P = \sum_{b} \Big( \prod_{c \in \mathrm{mult}_b} g_c \Big) \Big( \sum_{i,j} (G_b)_{ij}\, \mathbf{m}_{b,i} \mathbf{m}_{b,j} \Big) + \sum_{k} H_k \cdot E_k,$$

expanded with exact rational arithmetic over BTreeMap-indexed monomials, and accepted only if the residual polynomial total.sub(&prob.target) is identically zero.

## 5.2 Exact Rational $LDL^T$ Decomposition and Lean Kernel Verification

Passing psatz-check yields CERTIFIED (exact rational certificate verification passed). Because CERTIFIED relies on DMVK's own polynomial engine, psatz-lean goes further: it translates the verified certificate into a Lean 4 theorem and submits it to the Lean kernel for independent checking.

First, every verified PSD Gram matrix $G$ is decomposed into an exact sum of squares. The function gram_to_squares in psatz.rs performs exact rational symmetric Gaussian elimination ($LDL^T$) with simultaneous row and column permutations: at step $k$, if a nonzero diagonal pivot exists below, its row and column are swapped into position $k$ (swapping corresponding entries of previously stored L-columns and the basis permutation array); multipliers $l_{ik} = m_{ik}/p_k$ and Schur updates $m_{ij} \leftarrow m_{ij} - m_{ik} m_{kj}/p_k$ are applied. If all remaining diagonal entries vanish, positive semidefiniteness forces the remaining matrix to be identically zero and the loop terminates. The resulting positive rational weights $d_k = p_k$ and polynomials $q_k = \sum_r L_{rk} m_{\pi(r)}$ are internally cross-checked by exact polynomial expansion against $v^\top G v$ before returning.

Second, it constructs Lean proof terms that do not rely on DMVK's verifier. For each positive rational weight $d_k$, it emits sq_nonneg(q_k) (using Mathlib's theorem sq_nonneg : ∀ a : ℝ, 0 ≤ a ^ 2) and proves $d_k q_k^2 \geq 0$ with

mul_nonneg (by norm_num). Multi-constraint multiplier blocks apply mul_nonneg repeatedly to premise hypotheses $h_i : 0 \leq g_i$ rather than delegating to a monolithic black-box tactic. Equality tails $H_k E_k$ are rewritten to 0 via rw [h_c] (using premise $E_k = 0$) and simplified by ring.

In engineering practice, two further issues had to be solved for Lean export. First, Lean's default maxRecDepth of 512 overflows on single-line expressions with thousands of nested sums and squares, reporting maximum recursion depth has been reached and substituting sorryAx for failed declarations during error recovery. Our exporter sets set_option maxRecDepth 200000 and set_option maxHeartbeats 4000000 and splits the bridge identity into separate have lemmas closed by ring, avoiding a single 450,000-character nested term. Second, prove_with_lean never trusts exit codes alone: it checks the absence of compiler errors, the presence of the theorem name dmvk_psatz, and the absence of sorryAx in the #print axioms output.

Before this work, DMVK's Lean integration suffered a silent degradation on Windows: default full import Mathlib mapped a huge number of .olean files at once, causing failed to allocate ... .olean during probing and falling back silently to core tactics. We switched to narrow default imports (Mathlib.Basic.Real.Basic, Mathlib.Tactic.Ring, Mathlib.Tactic.NormNum, Mathlib.Tactic.Linarith, Mathlib.Tactic.FieldSimp, plus trigonometric modules when sin/cos occur), configurable via DMVK_MATHLIB_IMPORTS or DMVK_MATHLIB_FULL=1. Each tactic search now runs inside one Lean process per type candidate via a first combinator (guarded with <;> done or <;> ring against partial success of field_simp), and a global mutex serializes Lean child processes to protect Windows commit limits.

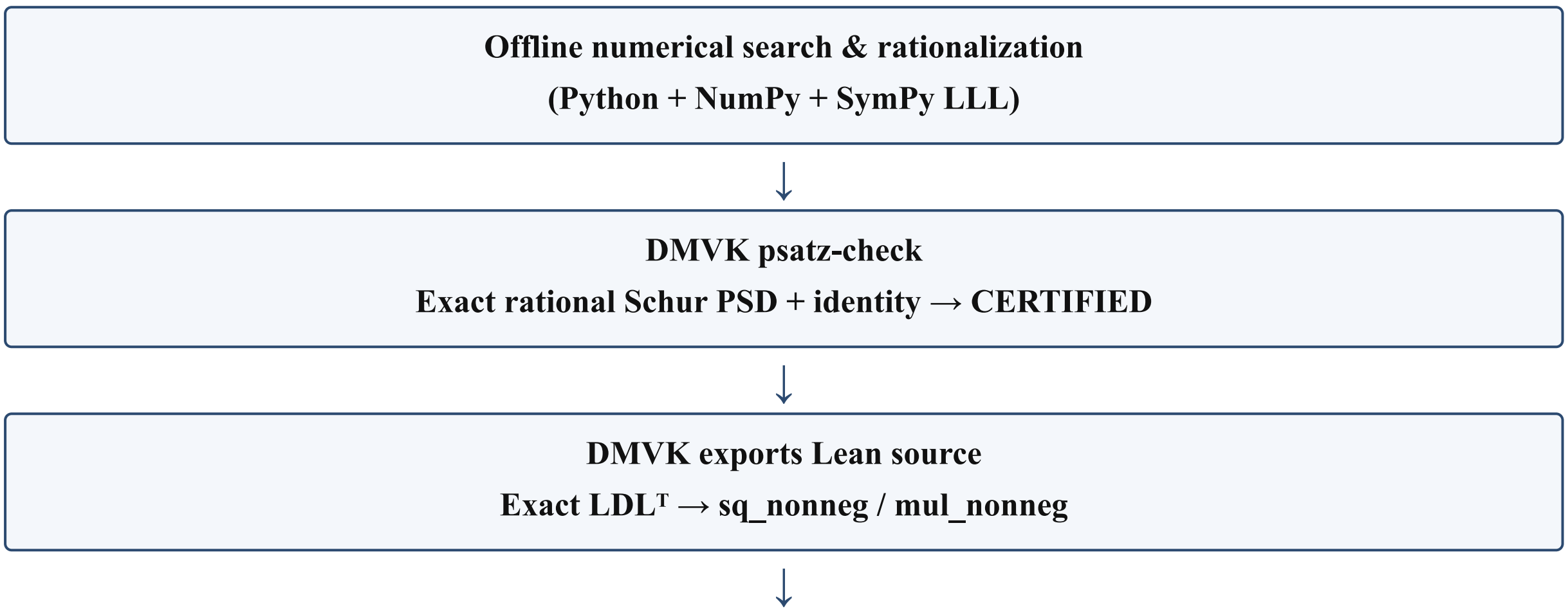

## 6. Verification Results, Equality Characterization, and Complementary Reproduction

### 6.1 Lean Proof of the Original Fractional Inequality and Verification Summary

Our deliverable goes beyond the cleared-denominator polynomial statement: the original fractional inequality itself is proved directly by the Lean kernel. After compiling Q2524918Poly.lean into Q2524918Poly.olean, Q2524918Original.lean imports Q2524918Poly and states theorem q2524918_original: for arbitrary reals x, y, z satisfying hx : 0 ≤ x, hy : 0 ≤ y, hz : 0 ≤ z, and hxyz : x ^ 2 + y ^ 2 + z ^ 2 = 12, it directly proves (x + y) / (4 + y * z) + (y + z) / (4 + x * z) + (x + z) / (4 + x * y) ≥ (3 : ℝ) / 2.

The bridge proof is fully transparent: it first establishes positivity of all three denominators ($d_1, d_2, d_3$ for $0 < 4 + yz$, $0 < 4 + xz$, $0 < 4 + xy$) via mul_nonneg and nlinarith, then instantiates dmvk_psatz at $u = x/2, v = y/2, w = z/2$ (passing w, v, u explicitly by name to avoid positional order mistakes). It proves the identity

$$\frac{x+y}{4+yz}+\frac{y+z}{4+xz}+\frac{x+z}{4+xy}=\frac{3}{2}+\frac{32\,P(x/2,y/2,z/2)}{(4+yz)(4+xz)(4+xy)}$$

using field_simp [ne_of_gt d1, ne_of_gt d2, ne_of_gt d3] followed by ring, proves the remaining fraction nonnegative by div_nonneg, and finishes with linarith. Even the constant $32$ in the identity is certified by the kernel's ring normalization rather than taken on trust.

**Table 5. Summary of results across five verification artifacts (three complementary exact-checking paths)**

| Channel | Target | Verdict | Key output and runtime |
| --- | --- | --- | --- |
| 1. DMVK psatz-check | Polynomial + 7 blocks | CERTIFIED | Exact rational PSD for all 7 blocks, zero residual |
| 2. DMVK psatz-lean | dmvk_psatz | PROVEN | Log 05: 219 s, only 3 standard axioms, no sorryAx |
| 3. Lean module .olean | Q2524918Poly.olean | Exit code 0 | Log 03: 206 s, 3 min 26 s (CPU only) |
| 4. Original theorem | q2524918_original | Exit code 0 | Axioms [propext, Classical.choice, Quot.sound] |
| 5. Stdlib Python script | Direct JSON recomputation | VERIFIED | Uses only json and Fraction; exact match |

The axiom list [propext, Classical.choice, Quot.sound] consists of Lean/Mathlib's three standard classical axioms (propositional extensionality, choice, and quotient soundness) and contains no sorryAx (Lean's placeholder axiom for unproved goals). Thus the original fractional inequality passes the Lean 4 kernel check; this conclusion rests on the trust assumptions of the Lean kernel, the Mathlib axiom system, and the correspondence between the formal statement and the problem.

## 6.2 Equality Characterization and Boundary Cases

**Theorem 6.1 (Equality holds if and only if $x=y=z=2$)**

Let $x,y,z\ge 0$ satisfy $x^2+y^2+z^2=12$. Then equality in the inequality holds if and only if $x=y=z=2$.

On the constraint set, $g=3+P/D$ and $P=S_0+uS_u+vS_v+wS_w+uvS_{uv}+vwS_{vw}+wuS_{wu}+H\,g_0$. Exact rational Schur-complement checks certify that every $S_b$ is PSD; moreover $Hg_0=0$ and $u,v,w,uv,vw,wu\ge 0$, so $P=0$ forces $S_0=0$.

Let $G_0\in\mathbb{Q}^{20\times 20}$ be the ordinary-basis Gram matrix of the free block $S_0$ on $\mathcal{M}_{\le 3}$, and let $T\in\mathbb{Q}^{20\times 19}$ be the difference-basis change matrix whose $j$-th column is $e_{j+1}-e_0$ (with the same basis ordering as the certificate and the constant first). Then $S_0=d^{\mathsf{T}}Q_0d$, where $d=T^{\mathsf{T}}v_{\mathcal{M}}$ is the vector of difference monomials, and

$$Q_0=(T^{\mathsf{T}}T)^{-1}T^{\mathsf{T}}G_0T(T^{\mathsf{T}}T)^{-1}.$$

Exact rational arithmetic on the certificate JSON verifies $G_0=TQ_0T^{\mathsf{T}}$ and symmetry of $Q_0$. An unpermuted exact $LDL^{\mathsf{T}}$ factorization of $Q_0$ yields $19$ strictly positive pivots (the smallest pivot is approximately $0.01035366261>0$; the exact rational value and full factorization are in log 06 and check_equality_unique.py). Hence $Q_0$ is positive definite, $S_0\ge 0$, and $S_0=0$ if and only if $d=0$. Since the difference basis contains $u-1,v-1,w-1$, this is equivalent to $u=v=w=1$, i.e. $x=y=z=2$. Conversely, at $x=y=z=2$ each of the three terms equals $1/2$, giving equality. □

This argument also covers the boundary: if any variable is zero, then $(u,v,w)\ne(1,1,1)$ and equality is impossible, so the inequality is strict on the boundary. For instance, when $w=0$ we have $u^2+v^2=3$ and $g=u+2v+u/(1+uv)>3$; at the vertex $(u,v,w)=(\sqrt{3},0,0)$ this gives $g=2\sqrt{3}\approx 3.464>3$. The denominator $D=(1+vw)(1+wu)(1+uv)\ge 1>0$ never vanishes in the nonnegative orthant.

```
python scripts/check_equality_unique.py certificates/q2524918_psatz_clean.json
# EQUALITY UNIQUE: Q_0 is positive definite (19/19 exact LDL^T pivots > 0;
# min pivot = ... ~= 0.01035366261).
# Therefore S_0=0 iff (u,v,w)=(1,1,1), and equality holds iff (x,y,z)=(2,2,2).
```

The certificate, original Lean sources, and verification logs are kept in a pinned public repository commit; the corrected stdlib-only Python verifier, the equality-check script, and the full supplementary bundle are supplied with the paper's appendix and supplementary/ (no DMVK installation is needed for re-checking). One caveat must be stated: during paper preparation a reviewer found that the early standalone_verify.py lacked a Gram symmetry check and a mult-index whitelist (a nonsymmetric matrix could be misjudged PSD, and an invalid constraint index silently fell through to $w$). The corrected script adds square/strict-symmetry checks, a {1,2,3} whitelist for mult, strict rational-string parsing, and a --self-test negative-case suite, and was re-run successfully on the same q2524918_psatz_clean.json. The pinned links below point to the public commit containing the certificate and Lean sources; the corrected verifier of record is supplementary/scripts/standalone_verify.py (SHA-256 6dff4235…4909cd):

```
# 下载证书（公开仓库固定提交）：
curl -L -o q2524918_psatz_clean.json https://raw.githubusercontent.com/xuanxixue/dmvk/df9bf96bf5e059ac4f6b252ed5f6e3a133f57b30/research/ineq_001/certificates/q2524918_psatz_clean.json
# 使用补充材料包中修订后的验证脚本（不依赖第三方库）：
python supplementary/scripts/standalone_verify.py q2524918_psatz_clean.json
# 预期输出：VERIFIED: exact rational Positivstellensatz identity and all 7 Gram blocks PSD
python supplementary/scripts/check_equality_unique.py q2524918_psatz_clean.json
# 预期输出：EQUALITY UNIQUE: Q_0 is positive definite (19/19 exact LDL^T pivots > 0; ...)
```

## 7. Limitations, Academic Conduct, and Tool Boundaries

(1) Template and search incompleteness. This method is not a complete automatic inequality prover: template degrees (up to degree 3 for $S_0$, 2 for $S_u$, 1 for pair blocks, 4 for $H$) were chosen by the researchers based on dimension and matrix size. For tighter or higher-dimensional inequalities, enlarging templates causes $O(n^{2d})$ parameter growth and raises the cost of LLL reduction and exact Schur-complement verification.

(2) Kernel compilation time and proof-term size. Because the exported Lean proof keeps square-sum expressions in expanded form, ring normalizes roughly $10^4$ cross terms in the bridge identity. A single full compilation of Q2524918Poly.lean therefore took 206 s (about 3.4 minutes) in the logged run and produces a 32.5 MB .olean file. Abstracting each linear form $q_k$ via local let bindings or pre-proved polynomial lemmas could reduce recompilation cost by more than an order of magnitude.

(3) Coverage boundaries of the new verifier. The new psatz-check and psatz-lean commands are currently exposed via CLI only (not yet wired into DMVK's HTTP or MCP servers), and do not feed back into kernel.rs's default verdict pipeline or the Proof Trace replay engine. Target relations accept only >= and <=; open-set constraints != and strict positivity claims are unsupported (inputs with > are treated under closed-set nonnegativity semantics).

(4) Statement on AI assistance and reproducibility. Problem screening, certificate-search code, DMVK module upgrades, and drafting of this paper were carried out collaboratively with an AI assistant (under the user's requirements of mathematical rigor and CPU-only hardware). However, no mathematical claim relies on language-model output: every positive assertion is certified by exact rational arithmetic and the Lean 4 kernel.

(5) Attribution, licensing, and publication norms. The original problem statement belongs to its MSE poster. The InequalityBench-Unified dataset is released under CC-BY-NC-4.0; non-commercial research and citation require retaining its attribution. If we subsequently post an answer on MSE, we have prepared an English draft containing both a self-contained standard-library Python verifier and pinned links to the Lean sources.

## 8. Conclusion

We study a cyclic inequality that had received no formal answer on Math Stack Exchange since 2017 (as of the API snapshot at 2026-12-25 03:32:52 UTC+8), produce an exact rational Positivstellensatz certificate with denominators dividing 20000, prove that equality holds if and only if $x = y = z = 2$, and give a sorry-free Lean 4.37.1 kernel proof of the original fractional statement. Equally important, this work validates a philosophy of upgrading verification tools whenever they fall short: by adding multi-block exact rational Positivstellensatz verification, exact $LDL^T$ decomposition, and Lean export to DMVK, we turned a result that a Python floating-point script could only search for into a mathematical theorem independently checkable on ordinary computers with a single-file standard-library script or a proof assistant. Toolchain upgrades and formal proofs reinforced each other: external certificates forced the verifier to cover stricter checks, and the strict verifier in turn caught subtle coordinate and scaling mistakes on the search side.

All external inequality checks in fractional or polynomial form, certificate-identity checks, and the equality-characterization check use exact rational arithmetic only; Lean compilation and checking ran on CPU without GPU, and no floating-point decision is used in any proof.

## Appendix A. Certificate Structure, Key Verifier Snippets, and Raw Output

This appendix presents the certificate structure, the core checking logic of the pure-Python standard-library verifier, and all raw verification outputs (including negative cases) in one place, so that the single paper is self-contained and independently auditable.

A constrained Positivstellensatz certificate on the constraint set $G_0 = u^2 + v^2 + w^2 - 3 = 0,\ u, v, w \geq 0$:

$$P = S_0 + u\,S_u + v\,S_v + w\,S_w + uv\,S_{uv} + vw\,S_{vw} + wu\,S_{wu} + H \cdot G_0 \tag{A.1}$$

Each $S_b$ is a sum of squares (via a Gram matrix $G_b$), and $H$ is a free polynomial. The closed blocks are:

**Appendix Table A1. Detailed specifications of the certificate blocks**

| Block | Multiplier | 基单项式数量（差基） | Gram 维数 | 说明 | Note |
| --- | --- | --- | --- | --- | --- |
| 0 | 1 | 20 | $20imes20$ | $S_0$ 对应双基 $\text{monos}_{\leq 3}$（20 项），差基 19 维 | $S_0$ on $\text{monos}_{\leq 3}$ (20, reduced 19) |
| 1 | $u$ | 10 | $10imes10$ | $S_u$ 对应 $\text{monos}_{\leq 2}$（10 项），差基 9 维 | $S_u$ on $\text{monos}_{\leq 2}$ (10, reduced 9) |
| 2 | $v$ | 10 | $10imes10$ | $S_v$ 对应 $\text{monos}_{\leq 2}$（10 项），差基 9 维 | $S_v$ on $\text{monos}_{\leq 2}$ (10, reduced 9) |
| 3 | $w$ | 10 | $10imes10$ | $S_w$ 对应 $\text{monos}_{\leq 2}$（10 项），差基 9 维 | $S_w$ on $\text{monos}_{\leq 2}$ (10, reduced 9) |
| 4 | $uv$ | 4 | $4imes4$ | $S_{uv}$ 对应 $\text{monos}_{\leq 1}$（4 项），差基 3 维 | $S_{uv}$ on $\text{monos}_{\leq 1}$ (4, reduced 3) |
| 5 | $vw$ | 4 | $4imes4$ | $S_{vw}$ 对应 $\text{monos}_{\leq 1}$（4 项），差基 3 维 | $S_{vw}$ on $\text{monos}_{\leq 1}$ (4, reduced 3) |
| 6 | $wu$ | 4 | $4imes4$ | $S_{wu}$ 对应 $\text{monos}_{\leq 1}$（4 项），差基 3 维 | $S_{wu}$ on $\text{monos}_{\leq 1}$ (4, reduced 3) |
| H 乘子 | $G_0$ | 35 | 自由系数 | $H$ 为 $\text{monos}_{\leq 4}$（35 项）多项式 | $H$ is on $\text{monos}_{\leq 4}$ (35 monomials) |

The `vars` field `["u","v","w"]` maps certificate `basis/exp` dimensions to the actual order of variables in the proposition string (it prevented a `w,v,u` vs `u,v,w` swap bug in this work).

The pure-Python verifier `standalone_verify.py` depends only on `json` and `fractions.Fraction`. The core workflow reads a JSON certificate, checks matrix dimensions and symmetry, performs exact Schur-complement PSD, and verifies a polynomial identity. The following excerpts cover the entry point and key checkers (the full script is in the supplementary bundle):

```python
# 以下为修订版 standalone_verify.py 的关键片段（节选；完整脚本见补充材料）
import json, re, sys
from fractions import Fraction as F

class CertError(ValueError):
    pass

_INT_RE = re.compile(r"^[+-]?[0-9]+$")
_RAT_RE = re.compile(r"^[+-]?[0-9]+/[0-9]+$")

def parse_rational(value, ctx):
    # 只接受整数或 "p/q"；拒绝浮点、小数串、科学计数法与布尔值
    if isinstance(value, bool):
        raise CertError(f"{ctx}: boolean is not a rational")
    if isinstance(value, int):
        return F(value)
    if isinstance(value, str):
        s = value.strip()
```

```
        if _INT_RE.match(s):
            return F(int(s))
        if _RAT_RE.match(s):
            num, den = s.split("/")
            d = int(den)
            if d == 0:
                raise CertError(f"{ctx}: zero denominator in {value!r}")
            return F(int(num), d)
        raise CertError(f"{ctx}: {value!r} is not an exact rational string")
    raise CertError(f"{ctx}: unsupported rational type {type(value).__name__}")

def check_symmetric_square(G, n, ctx):
    # 必须为 n×n 方阵，且逐项严格对称；先完整解析再判 PSD
    if not isinstance(G, list) or len(G) != n:
        raise CertError(f"{ctx}: wrong number of rows")
    a = [[parse_rational(G[i][j], f"{ctx}:gram[{i}][{j}]") for j in range(n)]
         for i in range(n)]
    for i in range(n):
        for j in range(i + 1, n):
            if a[i][j] != a[j][i]:
                raise CertError(f"{ctx}: Gram matrix is not symmetric")
    return a

def psd_exact(a):
    # 纯有理 Schur 补 / 对称主元消去；零对角块必须整体为零
    a = [row[:] for row in a]
    n = len(a)
    for k in range(n):
        piv = next((i for i in range(k, n) if a[i][i] != 0), None)
        if piv is None:
            return all(a[i][j] == 0 for i in range(k, n) for j in range(k, n))
        if a[piv][piv] < 0:
            return False
        if piv != k:
            a[k], a[piv] = a[piv], a[k]
            for r in a:
                r[k], r[piv] = r[piv], r[k]
        pv = a[k][k]
        for i in range(k + 1, n):
            if a[i][k] == 0:
                continue
            f = a[i][k] / pv
            for j in range(i, n):
                val = a[i][j] - f * a[k][j]
                a[i][j] = val
                a[j][i] = val
    return True

NONNEG_INDEX = {1: (1, 0, 0), 2: (0, 1, 0), 3: (0, 0, 1)}  # 1:u, 2:v, 3:w

def mult_poly(mult):
    cm = {(0, 0, 0): F(1)}
    for cidx in mult:
        if isinstance(cidx, bool) or not isinstance(cidx, int) or cidx not in NONNEG_INDEX:
            raise CertError(f"invalid mult index {cidx!r}")
        cm = poly_mul(cm, {NONNEG_INDEX[cidx]: F(1)})
    return cm

def verify(cert):
    # 省略部分结构校验与 poly_mul/poly_add 样板代码；核心流程如下：
    order = parse_var_order(cert)   # vars 必须是 ["u","v","w"] 的排列
    total = {}
    for bi, b in enumerate(cert["blocks"]):
        basis = check_basis(b.get("basis"), f"blocks[{bi}]")
        gram = check_symmetric_square(b.get("gram"), len(basis), f"blocks[{bi}]")
        cm = mult_poly(b.get("mult"))          # 白名单仅 {1,2,3}
        if not psd_exact(gram):
            raise CertError(f"blocks[{bi}]: Gram matrix is not PSD")
        basis_u = [tuple(e[k] for k in order) for e in basis]
        q = {}
        for i in range(len(basis)):
            for j in range(len(basis)):
```

```python
                c = gram[i][j]
                if c == 0:
                    continue
                m = tuple(x + y for x, y in zip(basis_u[i], basis_u[j]))
                q[m] = q.get(m, F(0)) + c
        total = poly_add(total, poly_mul(cm, q))
    g0 = {(2,0,0):F(1), (0,2,0):F(1), (0,0,2):F(1), (0,0,0):F(-3)}
    for ei, em in enumerate(cert["eq_mults"]):
        if em.get("constraint") != 0 or isinstance(em.get("constraint"), bool):
            raise CertError(f"eq_mults[{ei}] is not the sphere equality 0")
        h = {}
        for t in em["terms"]:
            exp_cert = parse_exps(t["exp"], f"eq_mults[{ei}].exp")
            coeff = parse_rational(t["coeff"], f"eq_mults[{ei}].coeff")
            exp_u = tuple(exp_cert[k] for k in order)
            h[exp_u] = h.get(exp_u, F(0)) + coeff
        total = poly_add(total, poly_mul(h, g0))
    # N、D 由定义展开；P=N-3D 与 total 做精确多项式字典逐项比较
    P = poly_add(N, {m: -3*c for m, c in D.items()})
    if P != total:
        raise CertError("polynomial identity mismatch")
    return {"blocks": len(cert["blocks"])}

# 完整入口还检查 schema=="psatz-v1"、eq_mults 约束下标、输出诊断并以 0/1/2 退出。
```

The following are the complete raw outputs, listed by tool–command–result, so no external logs are needed.

**Appendix Table A2. Raw output of the pure-Python verifier (standalone_verify.py)**

| Test Item | Command | Raw Output | Verdict |
| --- | --- | --- | --- |
| 真实证书验证 | python standalone_verify.py certificates/q2524918_psatz_clean.json | VERIFIED: exact rational Positivstellensatz identity and all 7 Gram blocks PSD (basis sizes [20, 10, 10, 10, 4, 4, 4], 1 equality multiplier, 24 monomials matched). | ✓ VERIFIED |
| 取等唯一性检查 | python scripts/check_equality_unique.py certificates/q2524918_psatz_clean.json | EQUALITY UNIQUE: Q_0 is positive definite (19/19 exact LDL^T pivots > 0; min pivot ~= 0.01035366261). Therefore S_0=0 iff (u,v,w)=(1,1,1), and equality holds iff (x,y,z)=(2,2,2). | ✓ UNIQUE |
| 自测反例套件 | python standalone_verify.py --self-test | self-test: all negative and positive checks passed | ✓ PASS |
| 反例 [0]（无效 mult） | python standalone_verify.py bad_mult0.json | REJECTED: blocks[].mult references constraint index 0, which is not a nonnegative constraint (allowed: 1=u, 2=v, 3=w; 0 is the equality constraint) | ✗ REJECTED (mult=[0] illegal) |
| 反例 [4]（越界） | python standalone_verify.py bad_mult4.json | REJECTED: blocks[].mult references constraint index 4, which is not a nonnegative constraint | ✗ REJECTED (mult=[4] out-of-range) |
| 反例非对称 Gram | python standalone_verify.py bad_gram.json | REJECTED: blocks[0]: Gram matrix is not symmetric: G[0][1]=10 != G[1][0]=0 | ✗ REJECTED (nonsymmetric) |
| 反例 "0.5" 小数串 | python standalone_verify.py decimal_gcd.json | REJECTED: blocks[1]:gram[0][0]: '0.5' is not an exact rational string | ✗ REJECTED (floating string '0.5') |

**Appendix Table A3. Raw output of DMVK psatz-check (CERTIFIED)**

| Tool | Command | Raw Output | Verdict |
|---|---|---|---|
| DMVK | dmvk.exe psatz-check "$CLAIM" certificates/q2524918_psatz_clean.json | 状态: CERTIFIED<br>说明: 精确 Positivstellensatz 证书：P = Σ mult_b·(v_bᵀG_b v_b) + Σ H_k·E_k；7 个 SOS 乘子块（全部精确有理 Schur 补 PSD 验证通过）+ 1 个等式约束乘子；多项式恒等式逐项精确相符（零浮点）<br>约束计数: 3 个非负乘子源约束, 1 个等式约束; 目标多项式 24 项 | ★ CERTIFIED |

**Appendix Table A4. Raw output of DMVK psatz-lean (PROVEN)**

| Tool | Command | Raw Output | Verdict |
|---|---|---|---|
| DMVK psatz-lean | DMVK_LEAN='D:\dmvktools\lean-4.37.1-windows\bin\lean.exe' DMVK_MATHLIB='D:\dmvktools\mathlib4-4.37.1' dmvk.exe psatz-lean "$CLAIM" certificates/q2524918_psatz_clean.json --out Q2524918Poly_dmvk.lean | 状态: PROVEN<br>复核: DMVK 精确有理 Positivstellensatz 证书验证 + Lean 4 内核独立验证通过（#print axioms 无 sorryAx）<br>Lean 源码: Q2524918Poly_dmvk.lean<br>Lean 输出: 'dmvk_psatz' depends on axioms: [propext, Classical.choice, Quot.sound]<br>--- exit code: 0, duration: 219s --- | ★ PROVEN (3m 39s) |

**Appendix Table A5. Raw output of Lean 4 kernel compilation**

| Theorem | Command | Raw Output | Verdict |
|---|---|---|---|
| Q2524918Poly.lean (dmvk_psatz) | LEAN_PATH=...; lean.exe -o Q2524918Poly.olean Q2524918Poly.lean | 『dmvk_psatz' depends on axioms: [propext, Classical.choice, Quot.sound]<br>--- exit code: 0, duration: 206s --- | √ 0 (3m 26s) |
| Q2524918Original.lean (q2524918_original) | LEAN_PATH=...; lean.exe -o Q2524918Original.olean Q2524918Original.lean | 『q2524918_original' depends on axioms: [propext, Classical.choice, Quot.sound]<br>--- exit code: 0, duration: 23s --- | √ 0 (23s) |

Every check runs on CPU only (no GPU). Wall times are 200–220 s. All raw outputs are shown in the tables above; no external files are needed to reproduce them.

## Appendix B (Optional). Minimal directory of the full supplementary bundle

Directory layout: `certificates/q2524918_psatz_clean.json`; `lean/Q2524918Poly.lean`, `Q2524918Original.lean`; `scripts/standalone_verify.py`, `check_equality_unique.py`; `snapshots/se_questions_2524918.json`, `se_answers_2524918.json`; `logs/01_python_standalone.log` through `06_equality_unique.log` plus `lean_path_windows.txt`; and the checksum manifest `SHA256SUMS` (certificate hash begins with `bd64dd00` and ends with `e97bb9`).